\documentclass[letterpaper]{article} % DO NOT CHANGE THIS
\usepackage[preprint]{aaai2027}
\usepackage[hyphens]{url}  % DO NOT CHANGE THIS
\usepackage{graphicx} % DO NOT CHANGE THIS
\usepackage{natbib}  % DO NOT CHANGE THIS AND DO NOT ADD ANY OPTIONS TO IT
\usepackage{caption} % DO NOT CHANGE THIS AND DO NOT ADD ANY OPTIONS TO IT
\usepackage{algorithm}
\usepackage{algorithmic}

\usepackage{newfloat}
\usepackage{listings}
\DeclareCaptionStyle{ruled}{labelfont=normalfont,labelsep=colon,strut=off} % DO NOT CHANGE THIS
\floatstyle{ruled}
\newfloat{listing}{tb}{lst}{}
\floatname{listing}{Listing}

\usepackage{booktabs}

\usepackage{tikz}
\usetikzlibrary{positioning,arrows.meta,calc}
\usepackage{makecell}
\usepackage{xspace}
\usepackage{tabularx}
\usepackage{mathtools}
\usepackage{amsfonts}
\usepackage{amsmath}
\usepackage{amssymb}
\usepackage{centernot}
\usepackage{xcolor}

\usepackage{amsthm}
\theoremstyle{definition}
\newtheorem{definition}{Definition}
\theoremstyle{plain}
\newtheorem{theorem}{Theorem}
\theoremstyle{plain}

\theoremstyle{plain}
\newtheorem{corollary}{Corollary}
\theoremstyle{plain}

\theoremstyle{plain}

\theoremstyle{remark}

\newcommand{\method}{\textsc{Provably Unforgettable RL}\xspace}
\newcommand{\methodabb}{\textsc{PURL}\xspace}

\title{\method: Formal Guarantees\\for Mitigating Catastrophic Forgetting in Continual Reinforcement Learning}
\author{
    Maksim Anisimov\textsuperscript{\rm 1}\corresponding,
    Matthew Wicker\textsuperscript{\rm 1},
    Francesco Belardinelli\textsuperscript{\rm 1}
}
\affiliations {
    \textsuperscript{\rm 1}Imperial College London\\
    m.anisimov23@imperial.ac.uk, m.wicker@imperial.ac.uk, f.belardinelli@imperial.ac.uk
}

\begin{document}

\maketitle

\begin{abstract}
In continual reinforcement learning (CRL), it is often important to reduce the risk of losing the agent's previously acquired skills -- commonly known as \emph{catastrophic forgetting}. Most existing methods attempt to solve this problem with heuristics based on regularisation, replay or policy architecture. Instead, we propose a method which provides \emph{formal guarantees for catastrophic forgetting mitigation} when training one shared policy without access to old-task data. We introduce \method (\methodabb) -- the first, to our knowledge, CRL approach that certifies the retained performance of RL policies while adapting to new tasks. Our method bridges together policy certification, model uncertainty and locally invariant domain framework. When compared to state-of-the-art methods, \methodabb achieves a highly competitive final performance while exhibiting the lowest average forgetting, in addition to having a formal upper bound on how much the agent can forget.
\end{abstract}


\section{Introduction}
Continual reinforcement learning (CRL) is aimed at developing policies that acquire new skills while encountering tasks sequentially~\citep{Rolnick2019CLEAR,Kaplanis2019PolicyConsolidation,Powers2022CORA}. A central problem in CRL is \emph{catastrophic forgetting} -- fine-tuning a policy to a new task can substantially degrade its performance (i.e. expected return) on old tasks~\citep{Kirkpatrick2017EWC}. This implies a stability-plasticity trade-off: preserving learned behaviour may reduce adaptability, while unconstrained updates may erase previously acquired skills. In RL, this problem is consequential because even slight changes in policy behaviour can lead to large degradation in expected return on old tasks.

Existing approaches in CRL typically rely on \textit{regularisation}~\citep{Kirkpatrick2017EWC,Kaplanis2019PolicyConsolidation,Schwarz2018ProgressCompress}, \textit{experience replay}~\citep{Rolnick2019CLEAR} or \textit{architecture design}~\citep{Rusu2016ProgressiveNN,Mallya2018PackNet} in order to mitigate catastrophic forgetting. Regularisation- and replay-based methods can reduce forgetting empirically but do not provide a certified lower bound on retained performance. Architecture-based methods preserve policies for previous tasks by freezing their parameters. This requires task-dependent policy or parameter selection rather than a single adapting policy. Thereby, the current state-of-the-art CRL methods may achieve low forgetting without having a \emph{formal guarantee} that future updates will retain a particular level of performance on old tasks for one shared policy.

This motivates the following question: \emph{can we adapt a single neural policy to new tasks with a guarantee that its expected return on previous tasks remains above a specified threshold without retaining old-task data for replay?} Two fields provide technical tools for this. Formal approaches for supervised continual learning -- InterContiNet and locally invariant domains -- constrain updates to parameter regions that satisfy user specifications~\citep{Wolczyk2022InterContiNet,ElmeckerPlakolm2026SafeUpdates}. Their guarantees are developed only for supervised learning settings and cannot be applied out of the box to RL. Separately, high-confidence policy improvement and policy certificates provide performance guarantees in RL~\citep{Thomas2015HCPI,Dann2019PolicyCertificates}, and confidence sets provide methods to handle unknown MDP dynamics~\citep{Jaksch2010UCRL}. Those approaches do not themselves provide a mechanism for certifying \emph{all} future updates of a shared neural policy in a sequence of tasks.

To fill in this gap, we introduce \method (\methodabb) -- a framework for certified performance retention in CRL. For each learned task, \methodabb constructs a performance certificate that verifies a lower bound on the policy's expected return. To deal with unknown MDPs, \methodabb uses interaction data to construct confidence sets for the true MDP and provides a high-confidence formal guarantee. The method then combines neural network verification and a linear program to identify a \emph{certified parameter region}, inside which every policy is guaranteed to satisfy the lower bound on expected returns in old tasks. During adaptation, policy updates are restricted to the intersection of those parameter regions. Previous-task data is discarded after certification while performance certificates and parameter regions are used for future updates. Our main contributions are:
\begin{itemize}
    \item \emph{Formal guarantee for performance retention in CRL} formulated as the preservation of lower bounds on previous-task expected returns under adaptation of a shared neural policy.

    \item \emph{\methodabb algorithm} which combines finite-horizon performance certificates, statistically valid MDP confidence sets, neural network verification and projected policy  optimisation to certify performance of policies in a retained parameter region without replaying previous-task trajectories.

    \item \emph{Empirical evaluation} that compares \methodabb to baselines in navigation and control task sequences. The experiments show near-zero forgetting of \methodabb across all environments, together with highly competitive final performance.
\end{itemize}
The code and details of experiments are provided at \url{https://github.com/maxanisimov/provably-unforgettable-rl}.

%%%%%%%%%%%%%%%%%%%%%%%%%%%%%%%%%%%%
\section{Related Work}
\subsubsection{Catastrophic Forgetting in Continual Learning}

\paragraph{Overview.} Methods for mitigating catastrophic forgetting in continual learning are often grouped into regularisation-, replay-, optimisation-and architecture-based approaches~\citep{Wang2024CLSurvey}. Table~\ref{tab:continual_learning_methods} compares relevant continual learning methods applicable to RL along three dimensions: whether a single shared policy is used across all tasks, whether old-task experiences must be replayed during subsequent training and whether a numerical lower bound on previous-task expected return is certified.

\begin{table}[t]
\centering
\caption{Comparison of continual learning approaches applicable to RL.
A certified return bound is a numerical lower bound on expected returns
in old tasks, not merely preservation of a frozen (task-specific) policy.}
\label{tab:continual_learning_methods}
\small
\setlength{\tabcolsep}{2pt}
\renewcommand{\arraystretch}{0.97}

\begin{tabular}{@{}lccc@{}}
\toprule
\textbf{Method} &
\shortstack{\textbf{Shared}\\\textbf{policy?}} &
\shortstack{\textbf{No old-task}\\\textbf{replay?}} &
\shortstack{\textbf{Certified}\\\textbf{return bound?}} \\
\midrule

\multicolumn{4}{@{}l}{\emph{Regularisation-based}} \\
\shortstack[l]{PC, EWC, P\&C,\\LwF$^{*}$, SI$^{*}$, MAS$^{*}$}
& $\checkmark$ & $\checkmark$ & $\times$ \\

\addlinespace[2pt]
\multicolumn{4}{@{}l}{\emph{Replay- and optimisation-based}} \\
CLEAR, GEM$^{*}$, A-GEM$^{*}$
& $\checkmark$ & $\times$ & $\times$ \\

\addlinespace[2pt]
\multicolumn{4}{@{}l}{\emph{Architecture-based}} \\
PNN, PackNet$^{*}$
& $\times$ & $\checkmark$ & $\times$ \\

\midrule
\textbf{\methodabb\ (ours)}
& $\checkmark$ & $\checkmark$ & $\checkmark$ \\
\bottomrule
\end{tabular}

\vspace{1mm}
\parbox{\columnwidth}{\scriptsize
\emph{Note:} $^{*}$Originally introduced outside of CRL
but adaptation is straightforward.
}
\end{table}

\paragraph{Regularisation-based methods.} Elastic Weight Consolidation (EWC) penalises changes in parameters estimated to be important in earlier tasks by estimating a Fisher information matrix~\citep{Kirkpatrick2017EWC}. In contrast, Synaptic Intelligence (SI) estimates the importance by measuring the parameter contributions to the changes in loss function during training~\citep{Zenke2017SI}, while Memory Aware Synapses (MAS) measures sensitivity of neural network outputs to parameter changes~\citep{Aljundi2018MAS}. Learning without Forgetting (LwF) encourages preserving previous model outputs via knowledge distillation on current-task inputs in a Lagrangian multiplier method~\citep{Li2018LwF}. Finally, Progress \& Compress (P\&C)~\citep{Schwarz2018ProgressCompress} combines an active column (neural network), knowledge base distillation and online EWC. These methods do not require replaying old-task episodes, but their soft penalties do not generally guarantee than an adapted neural policy satisfies a lower bound on its old-task expected returns.

\paragraph{Replay- and optimisation-based methods.} Continual Learning with Experience And Replay (CLEAR) is aimed at optimising the current-task objective with off-policy replay and behavioural cloning on stored previous-task trajectories~\citep{Rolnick2019CLEAR}. Gradient Episodic Memory (GEM)~\citep{LopezPaz2017GEM} and Average-GEM (A-GEM)~\citep{Chaudhry2019AGEM}, both originally developed for supervised continual learning, alter model update directions to avoid increases in the first-order approximation of losses on old-task data. CLEAR replays experience from previous tasks explicitly, while GEM and A-GEM need to store and use it to calculate the estimated loss for old tasks. \methodabb stores only performance certificates and parameter constraints instead of replay buffers for downstream adaptation.

\paragraph{Architecture-based methods.} Progressive Neural Networks (PNNs) add a new network for each task~\citep{Rusu2016ProgressiveNN}. Each new network is trained on its task while old ones are fixed, and the new network is connected to hidden layers of the previous network in order to facilitate transfer of learned features. PackNet~\citep{Mallya2018PackNet} uses iterative pruning and task-specific masks to allocate and freeze parameters. These methods prevent forgetting by essentially preserving task-specific networks and require either network selection or parameter masking at inference time. Conversely, our problem statement considers one adapting neural policy which can be used in any task of the sequence.

\paragraph{Certified model updates.} The closest preceding methods are the ones that certify regions of neural network parameters in supervised CL. InterContiNet (ICN) uses hyperrectangle training and interval bounds propagation to constrain task learning to nested parameter regions, thereby bounding forgetting in continual supervised learning~\citep{Wolczyk2022InterContiNet}. The Locally Invariant Domain (LID) framework generalises this approach by finding a maximal certified parameter region which can be either an orthotope or zonotope~\citep{ElmeckerPlakolm2026SafeUpdates}. Projecting a model update onto the certified parameter region therefore formally guarantees that the model satisfies a particular specification. In contrast to these continual supervised learning methods, \methodabb certifies the expected return of a neural policy in tasks modelled by Markov Decision Processes (MDPs). This requires handling sequential data, rewards and uncertainty regarding the task dynamics, rather than verifying a specification for the model quality on fixed datasets. 

\subsubsection{Formal Methods in Reinforcement Learning}

\paragraph{Policy performance and certificates.}
High-confidence policy improvement bounds the performance of candidate policies using data~\citep{Thomas2015HCPI}. \citet{Dann2019PolicyCertificates} introduce policy certificates that bound an agent's expected return during learning. These works motivate our use of performance certificates but in the context of neural policy parameter regions, not only for a particular policy.

\paragraph{MDP uncertainty and robust dynamic programming.}
Confidence sets over transition probabilities are a standard tool for statistically valid reasoning about unknown MDPs~\citep{Jaksch2010UCRL}. Robust MDP formulations are aimed at optimising or evaluating policies against epistemic uncertainty about the environment. Under appropriately rectangular uncertainty sets, robust Bellman recursion implies tractable dynamic programming~\citep{Iyengar2005RobustDP,Nilim2005RobustMDP}. We use these ideas to compute MDP confidence sets for tasks and construct performance certificates for them. In contrast to certification based on the MDP estimate, \methodabb yields a lower bound for the expected return in the true MDP at a specified confidence level.

\paragraph{Neural-network verification.}
Sound bounds on neural network logits can certify output properties over a set of perturbations applied either to input data or parameters. Interval Bound Propagation (IBP) provides cheap and oftentimes useful bounds, though conservative in theory~\citep{Gowal2019IBP}. Linear relaxation and branch-and-bound approaches such as \(\alpha\),\(\beta\)-CROWN can yield tighter bounds~\cite{Xu2021FastComplete,Wang2021BetaCROWN}, while mixed-integer programming offers sound and complete verification for network with piecewise activation functions~\citep{Tjeng2019MIPVerify}. Most verification formulations perturb model inputs while holding parameters fixed. Instead, our problem requires sound bounds under \emph{parameter} perturbations for parameter region certification.

\section{Preliminaries}
\paragraph{Continual reinforcement learning.} We consider a sequence of \(K\) reinforcement learning tasks. Each task is modelled as an episodic Markov Decision Process (MDP) \( \mathcal{M}^{\star}_{i} = (\mathcal{S}, \mathcal{A}, P_{i}^{\star}, r_{i}^{\star}, \rho_{i}^{\star}, \gamma, T) \), where \(\mathcal{S}\) is the state space, \(\mathcal{A}\) is the action space, \(P_{i}^{\star}:\mathcal{S}\times\mathcal{A}\times\mathcal{S} \rightarrow [0,1]\) is the transition dynamics, \(r_{i}^{\star}: \mathcal{S}\times\mathcal{A}\times\mathcal{S} \rightarrow \mathbb{R}\) is the reward function, \(\rho_{i}^{\star}:\mathcal{S} \rightarrow [0,1]\) is the initial state probability distribution, \(\gamma\) is the discount factor and \(T\) is the maximum episode length. We assume that \(\mathcal{S}\), \(\mathcal{A}\) and \(\gamma\) are shared across tasks.

\begin{definition}[Neural policy] A neural policy \(\pi_{\theta, \tau}(a \mid s): \mathcal{S}\times \mathcal{A} \rightarrow [0, 1]\) is a neural network with parameter vector \(\theta \in\mathbb{R}^{p}\) and temperature hyperparameter \(\tau\) that maps state-action pairs into probabilities.
\end{definition}

A policy $\pi_{\theta, \tau}$ has action logits \(z_{\theta}(s,a)\) and its mapping from the state space into action (softmax) probability distribution is as follows:
\begin{equation*}
    \pi_{\theta, \tau}(a \mid s) = \dfrac{e^{z_{\theta}(s,a)/\tau}}{\sum_{a' \in \mathcal{A}}e^{z_{\theta}(s,a')/\tau}}.
\end{equation*}
% The effect of the temperature \(\tau\) in the policy is as follows:
% \begin{itemize}
%     \item \(\tau \rightarrow 0^{+}\): policy approaches greedy action selection.
%     \item \(\tau = 1\): standard softmax policy.
%     \item \(\tau \rightarrow \infty\): policy approaches uniform action selection.
% \end{itemize}
We sometimes denote the neural policy as \(\pi\) for brevity.

%\begin{definition}[Trajectory] 
A \textit{trajectory} (a.k.a.~trace, rollout) is a sequence of state-action-reward tuples \((s_t, a_t, r_{t+1})\):
\begin{equation*}
    \xi = (s_0, a_0, r_1, s_1, a_1, ..., s_{T-1}, a_{T-1}, r_{T}, s_{T})
\end{equation*}.
%\end{definition}
%\begin{definition}[Trajectory measure] 
Then, the \textit{trajectory measure} \(\mathbb{P}^{\pi}_{\mathcal{M}}\) is the probability measure over trajectories induced by a policy \(\pi\) in the MDP \(\mathcal{M}\):
\begin{equation*}
    \mathbb{P}^{\pi}_{\mathcal{M}} = \rho(S_0) \prod_{t=0}^{T-1}\pi(A_t\mid S_t) P(S_{t+1}\mid S_t, A_t).
\end{equation*}
    
%\end{definition}

The \textit{value function} of the policy \(\pi\) in the MDP \(\mathcal{M}\) is its expected discounted return:
\begin{equation*}
    V^{\pi}_{\mathcal{M}}(s) = \mathbb{E}_{\mathbb{P}^{\pi}_{\mathcal{M}}} \left[ \sum_{k=0}^{\infty} \gamma^{k} R_{t+k+1} \mid S_t = s \right].
\end{equation*}

%\begin{definition}[Expected return averaged over the initial-state distribution]
The \textit{expected return} averaged over the initial-state distribution of policy \(\pi\) is
\begin{equation*}
    J_\mathcal{M}(\pi) \coloneqq \mathbb{E}_{S_0\sim \rho} [V^{\pi}_{\mathcal{M}}(S_0)].
\end{equation*}
In each task \(i\) modelled with the MDP \(\mathcal{M}^{\star}_i\), maximising \(J_{\mathcal{M}_{i}^{\star}}(\pi)\) is the goal of continual RL.
%\end{definition}

\paragraph{Neural-policy parameter regions.}
A parameter region $\Theta\subseteq\mathbb{R}^p$
induces a set of neural policies
\begin{equation*}
\Pi_{\Theta,\tau}
:=
\{\pi_{\theta,\tau}:\theta\in\Theta\}.
\label{eq:prelim_policy_region}
\end{equation*}
We primarily consider orthotopes
$\Theta=[\underline{\theta},\overline{\theta}]$,
defined by parameter interval. Such regions enable sound bounds on neural policy outputs and projected parameter updates.

\paragraph{Submartingales.}
A discrete-time stochastic process \(X_t\) is a \textit{submartingale} if and only if \(\mathbb{E} ( X_{t+1} | \mathcal{F}_t ) \geq X_t\),
% \begin{equation*}
%     \mathbb{E} ( X_{t+1} | \mathcal{F}_t ) \geq X_t,
% \end{equation*}
where \(\mathcal{F}_t\) is the filtration process, i.e. all available information at time \(t\). We use this property to derive sufficient conditions for certifying lower bounds on expected returns.

\paragraph{Problem formulation.} Given a sequence of \(
K\) tasks, each modelled by a separate MDP: \(\mathcal{M}_{1}, \mathcal{M}_{2}, ,\ldots, \mathcal{M}_{K}\), our goal is to provide a formal guarantee for how much performance a neural policy \(\pi_{\theta,\tau}\) retains for old tasks when adapting to new ones. Suppose that after being trained on \(\mathcal{M}_k\), the policy \(\pi_{\theta,\tau}\) achieves an expected return \(J^{*}_{k}\) and we collect the task data \(\mathcal{D}_{k}\).  When adapting to future tasks \(\mathcal{M}_{k+1}, ..., \mathcal{M}_{K}\), we want to formally certify \(J_{\mathcal{M}_{k}}(\pi) \geq J_{k}^{\mathrm{min}}\), where \(J_{k}^{\mathrm{min}} \leq J^{*}_{k}\) is selected by the user.

\section{Methodology}
\label{sec:methodology}

\subsubsection{Overview} \label{sec:purl-overview}

We propose Provably Unforgettable Reinforcement Learning (PURL), a framework
for sequentially adapting a shared policy while certifying minimum expected
returns on previously learned tasks. For a particular task, let $\pi_\theta$ denote the \emph{policy being certified}, with parameters $\theta\in\mathbb R^p$.
The framework applies to any discrete-action policy for which bounds on its action probabilities can be obtained over a parameter region. The behaviour policy used to collect training data need not coincide with $\pi_\theta$.

\begin{algorithm}[t]
\caption{Provably Unforgettable RL (PURL)}
\label{alg:purl-general}
\begin{algorithmic}[1]
\REQUIRE Tasks $1{:}K$, $\theta_0$, $\zeta_k$, $\delta_k$,
  temperature $\tau$
\STATE $\Theta_0^{\cap}\gets\mathbb R^p$
\FOR{$k=1,\ldots,K$}
\STATE Train policy from $\theta_{k-1}$ on task $k$ with projection
  onto $\Theta_{k-1}^{\cap}$; collect data $\mathcal D_k$
\STATE $\mathbb M_k\gets\textsc{ConfidenceSet}(\mathcal D_k,\delta_k)$
\STATE $\hat J_k\gets\textsc{CertifyParamRegion}(\{\theta_k\},\mathbb M_k)$
\STATE $J_k^{\min}\gets J_k^{\mathrm{low}}+
  \zeta_k(\hat J_k-J_k^{\mathrm{low}})$
\STATE $\Theta_k\gets\textsc{GrowParamRegion}
  (\theta_k,\Theta_{k-1}^{\cap},\mathbb M_k,J_k^{\min})$
\STATE $\Theta_k^{\cap}\gets\Theta_{k-1}^{\cap}\cap\Theta_k$;
  discard $\mathcal D_k$
\ENDFOR
\STATE \textbf{return} $\theta_K,\Theta_K^{\cap},(J_k^{\min})_{k\le K}$
\end{algorithmic}
\end{algorithm}

The overall workflow is provided in Algorithm~\ref{alg:purl-general}. After learning task $k$, PURL collects additional interaction data and uses it to construct an MDP confidence set. Then, it certifies the trained policy's return, and identifies a parameter region $\Theta_k$ containing the trained parameters. Every policy with parameters in $\Theta_k$ is guaranteed to meet a specified return threshold on task $k$ with high confidence. Later policy updates are projected onto the retained intersection $\Theta_k^{\cap}=\Theta_{k-1}^{\cap}\cap\Theta_k$, where $\Theta_0^{\cap}=\mathbb R^p$. The collected task data is discarded once its certified parameter region has been computed. 

\paragraph{MDP confidence set.}
\label{sec:purl-confidence}
Let $\mathcal D_k$ denote the transitions collected on task $k$, whose true finite-horizon MDP is $\mathcal M_k^\star$. We assume finite, fully observed state and action spaces and bounded rewards. From $\mathcal D_k$, we construct a confidence set $\mathbb M_k$ that satisfies
\begin{equation}
\label{eq:purl-confidence-coverage}
\mathbb P_{\mathcal D_k}\!\left(
\mathcal M_k^\star\in\mathbb M_k\right)\ge 1-\delta_k.
\end{equation}
We use $(s,a)$-rectangular transition uncertainty sets
$\mathcal P_k(s,a)\subseteq\Delta(\mathcal S)$, lower bounds
$\underline r_k(s,a,s')$ on the conditional mean rewards, and an admissible initial-state distribution set $\varrho_k$. Then, the \emph{coverage
event} $E_k=\{\mathcal M_k^\star\in\mathbb M_k\}$, the following holds jointly:
\begin{equation}
\label{eq:purl-model-containment}
\begin{aligned}
P_k^\star(\cdot\mid s,a)&\in\mathcal P_k(s,a),\\
r_k^\star(s,a,s')&\ge\underline r_k(s,a,s'),\\
\rho_k^\star&\in\varrho_k,
\end{aligned}
\end{equation}
for every $(s,a,s')$. Our implementation uses binomial-KL transition intervals and Hoeffding reward bounds. If an MDP was known, all uncertainty sets would be singletons and $E_k$ would be true deterministically. The coverage event is defined independently of which parameter region is subsequently selected.

\paragraph{From parameter regions to policy regions.}
\label{sec:purl-policy-relaxation}

Consider a parameter region $\Theta\subseteq\mathbb R^p$ (e.g. an orthotope in
our implementation). A neural network verification method (e.g. IBP) produces an outer approximation for each state $s$ $\mathcal Q_\Theta(s)\subseteq\Delta(\mathcal A)$
such that
\begin{equation}
\label{eq:purl-policy-cover}
\pi_\theta(\cdot\mid s)\in\mathcal Q_\Theta(s)
\quad\forall\theta\in\Theta,\ s\in\mathcal S.
\end{equation}
The corresponding rectangular policy relaxation is
\begin{equation}
\label{eq:purl-policy-set}
\Pi_\Theta=\{\pi:\pi(\cdot\mid s)\in
\mathcal Q_\Theta(s)\ \forall s\}.
\end{equation}
It contains every $\pi_\theta$ for $\theta\in\Theta$, but can also contain policies that are not representable by a single parameter vector. This relaxation is essential for tractable and sound certification.

The construction of $\mathcal Q_\Theta(s)$ depends on the policy class under consideration. For greedy policies, sound logit-gap bounds identify possible greedy actions over the policy set, and $\mathcal Q_\Theta(s)$ is the simplex supported on those actions. For stochastic policies, sound lower and upper bounds on action probabilities define an interval-constrained simplex. We obtain both using IBP, but any neural network verification method could be applied.

\paragraph{Robust certification of a policy region.}
\label{sec:purl-robust-certification}

Given a candidate parameter region for task k $\Theta$ and its MDP confidence set $\mathbb M_k$, PURL computes a finite-horizon robust performance certificate $B_{k,0:T}^\Theta$ by backward induction. Set $B_{k,T}^\Theta(s)=0$ for all states. For $t<T$, define the robust action value as
\begin{equation}
\label{eq:purl-robust-action}
\begin{aligned}
& \underline Q_{k,t}^\Theta(s,a)
= \min_{p\in\mathcal P_k(s,a)}\sum_{s'}p(s')\left[\underline r_k(s,a,s') +\gamma B_{k,t+1}^\Theta(s')\right].
\end{aligned}
\end{equation}
The certificate is
\begin{equation}
\label{eq:purl-robust-box-bellman}
B_{k,t}^\Theta(s)=
\begin{cases}
0, & s\in\mathcal S_{\mathrm{term}},\\[2pt]
\displaystyle\min_{q\in\mathcal Q_\Theta(s)}
\sum_a q(a)\underline Q_{k,t}^\Theta(s,a), & \text{otherwise}.
\end{cases}
\end{equation}
Here $\mathcal S_{\mathrm{term}}$ consists of zero-reward absorbing states.
The resulting certified expected return is
\begin{equation}
\label{eq:purl-box-lower-value}
L_k(\Theta)=\min_{\rho\in\varrho_k}
\sum_s\rho(s)B_{k,0}^\Theta(s).
\end{equation}
The inner minimisation in~\eqref{eq:purl-robust-action} accounts for MDP
uncertainty, while the outer minimisation
in~\eqref{eq:purl-robust-box-bellman} accounts for every action distribution
permitted by $\Theta$. Both are linear programmes when the uncertainty and
policy sets are interval-constrained simplices. 

\begin{theorem}[Uniform parameter-region certification]
\label{thm:purl-uniform}
Assume the confidence-set coverage property
\eqref{eq:purl-confidence-coverage} and sound policy enclosures
\eqref{eq:purl-policy-cover}. On $E_k$, simultaneously for every parameter
region $\Theta$ and every $\theta\in\Theta$,
\begin{equation}
\label{eq:purl-uniform-guarantee}
J_k(\pi_\theta)\ge L_k(\Theta).
\end{equation}
Consequently, the guarantee holds with probability at least $1-\delta_k$ over the data. In particular, $\Theta$ and its return threshold may be selected using the same data as the confidence set.
\end{theorem}

The result follows because the recursion produces a robust Bellman lower bound for every distribution in $\mathcal Q_\Theta(s)$ and every MDP in $\mathbb M_k$. 

\paragraph{Certified continual adaptation.}
\label{sec:purl-continual}

Let $\theta_k$ be the policy parameters after learning task $k$. PURL first computes the singleton certificate
$\hat J_k=L_k(\{\theta_k\})$. A desired retention threshold may be specified directly. In our experiments, it is selected as
\begin{equation}
\label{eq:purl-retention-threshold}
J_k^{\min}=J_k^{\mathrm{low}}+
\zeta_k(\hat J_k-J_k^{\mathrm{low}}),\quad \zeta_k\in(0,1],
\end{equation}
where $J_k^{\mathrm{low}}\le\hat J_k$ is a valid lower return reference. The algorithm then searches for a large parameter box satisfying
\begin{equation}
\label{eq:purl-grow-feasibility}
\theta_k\in\Theta_k\subseteq\Theta_{k-1}^{\cap},
\qquad L_k(\Theta_k)\ge J_k^{\min}.
\end{equation}
The certified region search is based on heuristics, so its formal soundness depends on the
final verification by \textsc{CertifyParamRegion}.
If no enlarged region passes verification, the singleton $\{\theta_k\}$ remains feasible
under~\eqref{eq:purl-retention-threshold}. After certification, all later
policy updates are projected onto $\Theta_k^{\cap}$, and $\mathcal D_k$ is discarded.

\begin{corollary}[Formal multi-task performance retention guarantee]
\label{cor:purl-continual}
Suppose each task $k$ produces a region satisfying
\eqref{eq:purl-grow-feasibility}. Then, with probability at least
$1-\sum_{k=1}^K\delta_k$, simultaneously for every task $k\le K$,
\begin{equation}
\label{eq:purl-multitask}
\forall i\le k,\ \forall\theta\in\Theta_k^{\cap}:
\quad J_i(\pi_{\theta})\ge J_i^{\min}.
\end{equation}
Thus, every subsequent projected policy update preserves the guarantees of all previously certified tasks. For known task MDPs, the result is deterministic.
\end{corollary}

A union bound over $E_1,\ldots,E_K$ establishes the corollary. During training on task $k$, the guarantee
applies to previously completed tasks, but not necessarily to task $k$ until its certified parameter region is computed. Algorithms~\ref{alg:purl-general}-\ref{alg:purl-general-certify} summarise PURL and its parameter region verification. 
% Implementation-specific box search and the resulting bounds on continual-learning metrics will be presented in Appendix.

\paragraph{Certified bounds for continual learning metrics.} Let $J^{\mathrm{high}}_{k}$ be the highest possible expected return in task \(k\), $J^{\mathrm{low}}_{k}$ the minimum expected return. Denote the scaled (expected) return as $\widetilde J_k=(J_k-J^{\mathrm{low}}_{k})/(J^{\mathrm{high}}_{k}-J^{\mathrm{low}}_{k})\in[0,1]$. Set $\widetilde{J}^{\mathrm{min}}_{k}=\max\{0,(J^{\mathrm{min}}_{k}-J^{\mathrm{low}}_{k})/(J^{\mathrm{high}}_{k}-J^{\mathrm{low}}_{k})\}$. For a final task, we use its singleton return lower bound.

Given a scaled return $\widetilde J_k(\pi)=(J_k(\pi)-J^{\mathrm{low}}_k)/(J^{\mathrm{high}}_k-J^{\mathrm{low}}_k)$ and a  policy after learning task $j$ $\pi_j$, we compute the evaluation metrics are Average Performance, Average Incremental Performance (AIP) and Average Forgetting (AF)~\citep{Wang2024CLSurvey}:
\begin{equation}\label{eq:metrics}
\begin{aligned}
\mathrm{AP}&=\dfrac{1}{K}\sum_k\widetilde J_k(\pi_K),\\
\mathrm{AIP}&=\dfrac{1}{K}\sum_{j=1}^{K}j^{-1}\sum_{i\le j}\widetilde J_i(\pi_j),\\
\mathrm{AF}&=\dfrac{1}{K-1}\sum_{i<K}\left[\max_{i\le k\le K}\widetilde J_i(\pi_k)-\widetilde J_i(\pi_K)\right].
\end{aligned}
\end{equation}
Including $j=K$ in the maximum ensures $\mathrm{AF}\ge0$. On the joint event \(\bigcap_{k}E_k\), the normalised final average performance (AP), average incremental performance (AIP), and average forgetting (AF) satisfy:
\begin{equation}\label{eq:metric-bounds}
\begin{aligned}
\mathrm{AP}&\ge \dfrac{1}{K}\sum_{k=1}^K\widetilde{J}^{\mathrm{min}}_{k},\\
\mathrm{AIP}&\ge \dfrac{1}{K}\sum_{k=1}^K \dfrac{1}{k}\sum_{i\le k}\widetilde{J}^{\mathrm{min}}_{i},\\
\mathrm{AF}&\le\dfrac{1}{K-1}\sum_{k<K}(1-\widetilde{J}^{\mathrm{min}}_{k}).
\end{aligned}
\end{equation}
The AF inequality uses the trivial upper bound $1$ for the scaled expected return. 
% Proofs will be provided in Appendix~\ref{app:proofs}.

\begin{algorithm}[t]
\caption{\textsc{CertifyParamRegion}$(\Theta,\mathbb M_k)$}
\label{alg:purl-general-certify}
\begin{algorithmic}[1]
\FORALL{$s\notin\mathcal S_{\mathrm{term}}$}
\STATE $\mathcal Q_\Theta(s)\gets
  \textsc{SoundPolicyRelaxation}(\Theta,s)$
\ENDFOR
\STATE $B_{k,T}^\Theta(s)\gets0$ for all $s\in\mathcal S$
\FOR{$t=T-1,\ldots,0$}
\FORALL{$s\notin\mathcal S_{\mathrm{term}}$}
\FORALL{$a\in\mathcal A$}
\STATE Compute $\underline Q_{k,t}^\Theta(s,a)$ by
  \eqref{eq:purl-robust-action}
\ENDFOR
\STATE Compute $B_{k,t}^\Theta(s)$ by
  \eqref{eq:purl-robust-box-bellman}
\ENDFOR
\STATE $B_{k,t}^\Theta(s)\gets0$ for $s\in\mathcal S_{\mathrm{term}}$
\ENDFOR
\STATE \textbf{return} $L_k(\Theta)$ by
  \eqref{eq:purl-box-lower-value}
\end{algorithmic}
\end{algorithm}

\section{Experiments}
\label{sec:experiments}

\begin{figure}[t]
\centering
\includegraphics[width=.87\columnwidth]{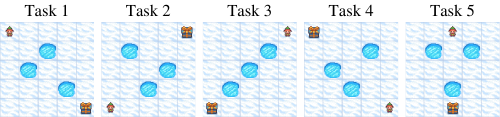}
\includegraphics[width=.99\columnwidth]{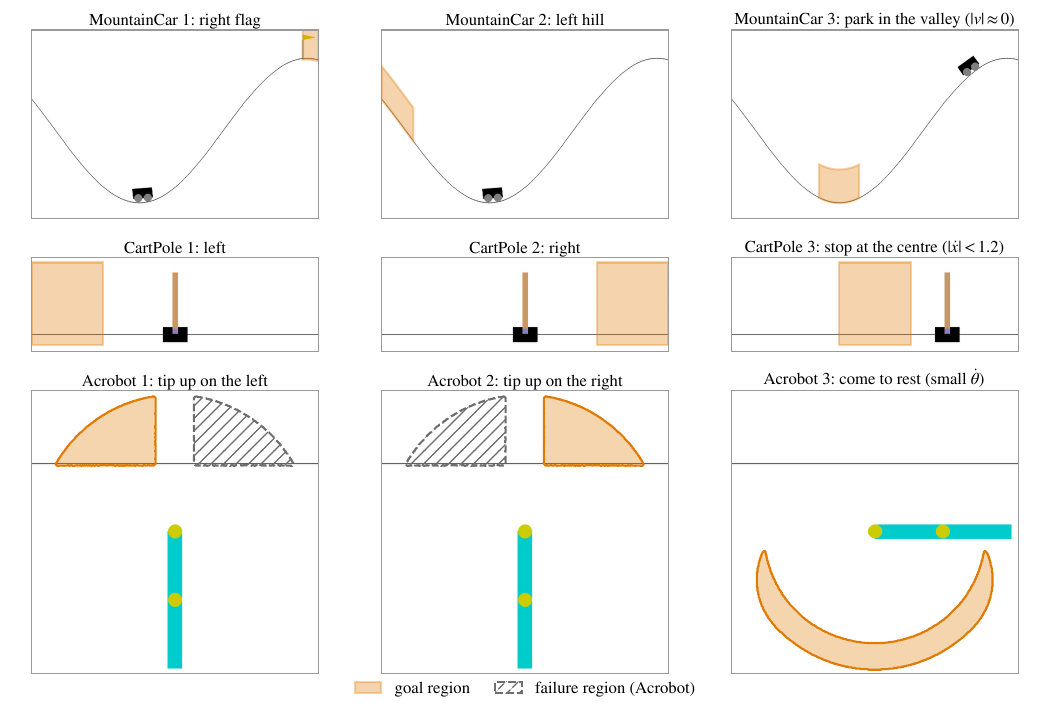}
\caption{Task-incremental learning sequences: slippery FrozenLake (top) and control sequences MountainCar, CartPole and Acrobot (bottom).}
\label{fig:task-sequences}
\end{figure}

% \subsection{Experimental Setup}
\paragraph{Task sequences.}
We evaluate \methodabb on four task-incremental learning (TIL) sequences (Fig.~\ref{fig:task-sequences}), using a one-hot task identifier appended to the policy input. FrozenLake~\citep{Towers2025Gymnasium} is a slippery $5\times5$ grid with five tasks, four actions,
reward $1$ at the goal, $T=50$ and $\gamma=0.98$.
All control tasks sequences have three tasks. Discrete-state MountainCar~\citep{Voloshion2022DiscreteMountainCar}
is a $32\times32$ bin-resampling MDP (1,024 states, three actions), with right-flag, left-hill and valley-parking objectives. CartPole has 6,561 discretised states, two actions and left, right and centre objectives. Acrobot uses a tile-coded finite MDP with three actions and three objectives (left tip, right tip, rest). Each control task has $T=200$ and $\gamma=1$.

\begin{table}[h]
\centering\footnotesize\setlength{\tabcolsep}{3pt}
\caption{Task-sequence configurations. Control suites use one million environment steps per task.}
\label{tab:task-details}
\begin{tabular}{@{}lcccc@{}}
\toprule
Sequence & $|\mathcal S|$ & $|\mathcal A|$ & Tasks & RL algorithm\\
\midrule
FrozenLake $5\times5$ & 25 & 4 & 5 & PPO\\
MountainCar & 1024 & 3 & 3 & SAC\\
CartPole & 6561 & 2 & 3 & SAC\\
Acrobot & finite tile & 3 & 3 & PPO\\
Four rooms & finite grid & 4 & 4 & PPO\\
\bottomrule
\end{tabular}
\end{table}

\paragraph{Training and baselines.}
PPO~\citep{Schulman2017PPO} is used for FrozenLake and Acrobot,
and discrete-action SAC~\citep{Haarnoja2018SAC,Christodoulou2019DiscreteSAC}
for MountainCar and CartPole. Control tasks are trained for
one million environment steps each. Policies on the control
suites have two 64-unit ReLU hidden layers. Shared-policy methods
use one shared critic (state-value for PPO, Q-functions for SAC),
whereas architecture-based methods and the active column of P\&C use task-specific critics by design.

Our main experiments certify and evaluate greedy policies.
We primarily compare \methodabb with replay-free methods using
a single shared policy because they share essentially the same set of assumptions. Replay-based and architecture-based methods serve as additional references. 
% Full implementation details and baseline configurations will be provided in Appendix~\ref{app:experiments}.

\paragraph{Evaluation metrics.}
We evaluate continual-learning performance using Average
Performance (AP), Average Incremental Performance (AIP)
and Average Forgetting (AF), defined on normalised expected
returns as introduced previously. Expected returns are
computed exactly on the finite task MDPs, while learning
curves additionally evaluate intermediate checkpoints.

\subsection{Task-Incremental Learning}

\begin{table*}[t]
\centering
\caption{Final average performance (AP), average incremental performance (AIP) and average forgetting (AF) on finite task MDPs, mean $\pm$ s.e. over ten seeds. All returns are normalised by task-specific $J^{\mathrm{low}}_k,J^{\mathrm{high}}_k$. Exact expected values are computed on the true finite MDPs. \textbf{Bold}: replay-free shared-policy methods whose 95\%-confidence intervals (mean $\pm1.96$ s.e.) overlap the best method's value. The separate joint-training reference has no sequential AIP/AF. 
% Certification protocol: Sec.~\ref{sec:experiments-protocol} and Appendix~\ref{app:experiments}.
}
\label{tab:crl-metrics}
\scriptsize
\setlength{\tabcolsep}{1.7pt}
\renewcommand{\arraystretch}{0.92}
\resizebox{\textwidth}{!}{%
\begin{tabular}{@{}l*{12}{c}@{}}
\toprule
 & \multicolumn{3}{c}{FrozenLake $5\times5$} & \multicolumn{3}{c}{MountainCar} & \multicolumn{3}{c}{CartPole} & \multicolumn{3}{c}{Acrobot}\\
\cmidrule(lr){2-4}\cmidrule(lr){5-7}\cmidrule(lr){8-10}\cmidrule(lr){11-13}
Method & AP $\uparrow$ & AIP $\uparrow$ & AF $\downarrow$ & AP $\uparrow$ & AIP $\uparrow$ & AF $\downarrow$ & AP $\uparrow$ & AIP $\uparrow$ & AF $\downarrow$ & AP $\uparrow$ & AIP $\uparrow$ & AF $\downarrow$\\
\midrule
\textbf{PURL (ours)} & 0.636{\scriptsize$\pm$0.051} & 0.790{\scriptsize$\pm$0.031} & \textbf{0.000}{\scriptsize$\pm$0.000} & \textbf{0.858}{\scriptsize$\pm$0.031} & \textbf{0.879}{\scriptsize$\pm$0.017} & \textbf{0.000}{\scriptsize$\pm$0.000} & \textbf{0.955}{\scriptsize$\pm$0.002} & \textbf{0.954}{\scriptsize$\pm$0.003} & \textbf{0.000}{\scriptsize$\pm$0.000} & \textbf{0.618}{\scriptsize$\pm$0.029} & \textbf{0.727}{\scriptsize$\pm$0.025} & \textbf{0.000}{\scriptsize$\pm$0.000} \\
\midrule
\multicolumn{13}{@{}l}{\emph{I. Replay-free and shared policy}} \\
LwF & \textbf{0.900}{\scriptsize$\pm$0.028} & \textbf{0.950}{\scriptsize$\pm$0.010} & 0.088{\scriptsize$\pm$0.033} & \textbf{0.865}{\scriptsize$\pm$0.009} & \textbf{0.872}{\scriptsize$\pm$0.013} & 0.009{\scriptsize$\pm$0.004} & \textbf{0.952}{\scriptsize$\pm$0.002} & \textbf{0.952}{\scriptsize$\pm$0.003} & \textbf{0.001}{\scriptsize$\pm$0.000} & \textbf{0.705}{\scriptsize$\pm$0.027} & \textbf{0.773}{\scriptsize$\pm$0.029} & \textbf{0.003}{\scriptsize$\pm$0.003} \\
EWC & 0.298{\scriptsize$\pm$0.049} & 0.499{\scriptsize$\pm$0.017} & 0.796{\scriptsize$\pm$0.051} & 0.389{\scriptsize$\pm$0.073} & 0.625{\scriptsize$\pm$0.036} & 0.556{\scriptsize$\pm$0.072} & 0.582{\scriptsize$\pm$0.040} & 0.757{\scriptsize$\pm$0.022} & 0.558{\scriptsize$\pm$0.061} & 0.568{\scriptsize$\pm$0.035} & \textbf{0.682}{\scriptsize$\pm$0.026} & \textbf{0.060}{\scriptsize$\pm$0.035} \\
SI & 0.290{\scriptsize$\pm$0.044} & 0.523{\scriptsize$\pm$0.030} & 0.814{\scriptsize$\pm$0.055} & 0.377{\scriptsize$\pm$0.066} & 0.616{\scriptsize$\pm$0.026} & 0.666{\scriptsize$\pm$0.065} & 0.584{\scriptsize$\pm$0.058} & 0.755{\scriptsize$\pm$0.030} & 0.555{\scriptsize$\pm$0.088} & \textbf{0.589}{\scriptsize$\pm$0.034} & \textbf{0.705}{\scriptsize$\pm$0.031} & \textbf{0.007}{\scriptsize$\pm$0.007} \\
MAS & 0.306{\scriptsize$\pm$0.033} & 0.519{\scriptsize$\pm$0.015} & 0.787{\scriptsize$\pm$0.037} & 0.505{\scriptsize$\pm$0.051} & 0.658{\scriptsize$\pm$0.026} & 0.530{\scriptsize$\pm$0.060} & 0.534{\scriptsize$\pm$0.052} & 0.724{\scriptsize$\pm$0.022} & 0.628{\scriptsize$\pm$0.078} & 0.559{\scriptsize$\pm$0.039} & \textbf{0.677}{\scriptsize$\pm$0.036} & 0.085{\scriptsize$\pm$0.030} \\
PC & 0.236{\scriptsize$\pm$0.024} & 0.474{\scriptsize$\pm$0.009} & 0.916{\scriptsize$\pm$0.028} & 0.441{\scriptsize$\pm$0.049} & 0.625{\scriptsize$\pm$0.027} & 0.637{\scriptsize$\pm$0.058} & 0.585{\scriptsize$\pm$0.034} & 0.789{\scriptsize$\pm$0.014} & 0.552{\scriptsize$\pm$0.051} & 0.289{\scriptsize$\pm$0.011} & 0.275{\scriptsize$\pm$0.031} & 0.361{\scriptsize$\pm$0.057} \\
Fine-tuning & 0.210{\scriptsize$\pm$0.012} & 0.457{\scriptsize$\pm$0.005} & 0.946{\scriptsize$\pm$0.015} & 0.342{\scriptsize$\pm$0.046} & 0.591{\scriptsize$\pm$0.024} & 0.725{\scriptsize$\pm$0.069} & 0.517{\scriptsize$\pm$0.036} & 0.722{\scriptsize$\pm$0.018} & 0.657{\scriptsize$\pm$0.053} & 0.304{\scriptsize$\pm$0.027} & 0.552{\scriptsize$\pm$0.016} & 0.649{\scriptsize$\pm$0.039} \\
\midrule
\multicolumn{13}{@{}l}{\emph{II. Replay- and optimisation-based (old-task data replay)}} \\
CLEAR & 0.909{\scriptsize$\pm$0.019} & 0.941{\scriptsize$\pm$0.010} & 0.084{\scriptsize$\pm$0.023} & 0.719{\scriptsize$\pm$0.035} & 0.830{\scriptsize$\pm$0.012} & 0.066{\scriptsize$\pm$0.023} & 0.930{\scriptsize$\pm$0.003} & 0.938{\scriptsize$\pm$0.003} & 0.009{\scriptsize$\pm$0.002} & 0.609{\scriptsize$\pm$0.027} & 0.717{\scriptsize$\pm$0.015} & 0.395{\scriptsize$\pm$0.035} \\
GEM & 0.686{\scriptsize$\pm$0.034} & 0.748{\scriptsize$\pm$0.028} & 0.269{\scriptsize$\pm$0.043} & 0.789{\scriptsize$\pm$0.039} & 0.848{\scriptsize$\pm$0.018} & 0.041{\scriptsize$\pm$0.011} & 0.939{\scriptsize$\pm$0.003} & 0.944{\scriptsize$\pm$0.003} & 0.022{\scriptsize$\pm$0.003} & 0.514{\scriptsize$\pm$0.051} & 0.684{\scriptsize$\pm$0.032} & 0.359{\scriptsize$\pm$0.054} \\
A-GEM & 0.678{\scriptsize$\pm$0.034} & 0.737{\scriptsize$\pm$0.021} & 0.351{\scriptsize$\pm$0.046} & 0.792{\scriptsize$\pm$0.035} & 0.842{\scriptsize$\pm$0.017} & 0.041{\scriptsize$\pm$0.014} & 0.945{\scriptsize$\pm$0.002} & 0.947{\scriptsize$\pm$0.003} & 0.015{\scriptsize$\pm$0.002} & 0.512{\scriptsize$\pm$0.053} & 0.685{\scriptsize$\pm$0.030} & 0.364{\scriptsize$\pm$0.042} \\
\midrule
\multicolumn{13}{@{}l}{\emph{III. Architecture-based (task-specific policy / mask)}} \\
PNN & 0.895{\scriptsize$\pm$0.009} & 0.904{\scriptsize$\pm$0.009} & 0.000{\scriptsize$\pm$0.000} & 0.694{\scriptsize$\pm$0.025} & 0.815{\scriptsize$\pm$0.023} & 0.000{\scriptsize$\pm$0.000} & 0.930{\scriptsize$\pm$0.005} & 0.937{\scriptsize$\pm$0.004} & 0.000{\scriptsize$\pm$0.000} & 0.664{\scriptsize$\pm$0.041} & 0.553{\scriptsize$\pm$0.056} & 0.000{\scriptsize$\pm$0.000} \\
PackNet & 0.927{\scriptsize$\pm$0.010} & 0.959{\scriptsize$\pm$0.009} & 0.000{\scriptsize$\pm$0.000} & 0.792{\scriptsize$\pm$0.048} & 0.877{\scriptsize$\pm$0.031} & 0.000{\scriptsize$\pm$0.000} & 0.945{\scriptsize$\pm$0.001} & 0.949{\scriptsize$\pm$0.003} & 0.000{\scriptsize$\pm$0.000} & 0.605{\scriptsize$\pm$0.023} & 0.621{\scriptsize$\pm$0.038} & 0.000{\scriptsize$\pm$0.000} \\
Single-task & 0.865{\scriptsize$\pm$0.011} & 0.920{\scriptsize$\pm$0.013} & 0.000{\scriptsize$\pm$0.000} & 0.711{\scriptsize$\pm$0.027} & 0.849{\scriptsize$\pm$0.014} & 0.000{\scriptsize$\pm$0.000} & 0.940{\scriptsize$\pm$0.003} & 0.948{\scriptsize$\pm$0.003} & 0.000{\scriptsize$\pm$0.000} & 0.630{\scriptsize$\pm$0.032} & 0.550{\scriptsize$\pm$0.048} & 0.000{\scriptsize$\pm$0.000} \\
\midrule
\multicolumn{13}{@{}l}{\emph{IV. Joint training (reference)}} \\
Multitask (joint) & 0.851{\scriptsize$\pm$0.033} & N/A & N/A & 0.690{\scriptsize$\pm$0.033} & N/A & N/A & 0.950{\scriptsize$\pm$0.002} & N/A & N/A & 0.837{\scriptsize$\pm$0.010} & N/A & N/A \\
\bottomrule
\end{tabular}}
\end{table*}

\paragraph{Performance and forgetting.}
Table~\ref{tab:crl-metrics} reports the final task-incremental learning results. \methodabb achieves AF $0.000$ in FrozenLake, MountainCar and Acrobot and $0.001$ in CartPole, comparable to the architecture-based methods. Among replay-free methods with a shared policy, \methodabb and LwF tend to have the best performance. \methodabb achieves
AP $0.878$ on MountainCar and $0.954$ on CartPole,
close to LwF ($0.865$ and $0.952$, respectively).
However, \methodabb trails LwF on FrozenLake ($0.729$ versus
$0.900$) and Acrobot ($0.610$ versus $0.705$).
This illustrates the stability--plasticity trade-off:
restricting policy updates to certified parameter regions
protects previous-task performance but may limit plasticity. Replay-based CLEAR achieves higher AP on FrozenLake
($0.909$), but requires storing previous-task data and
still exhibits forgetting (AF $0.084$).

\begin{figure}[t]
\centering
\includegraphics[width=\columnwidth]{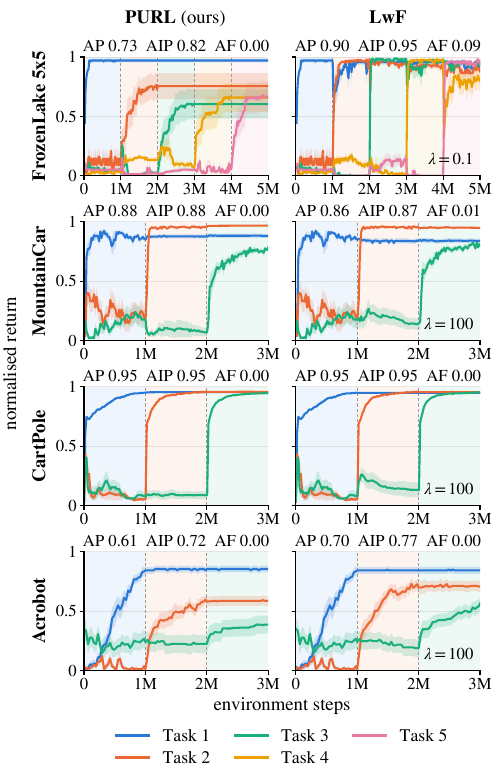}
\caption{Normalised greedy-policy return during sequential training: \methodabb (top) versus the best LwF setting per sequence (bottom; $\lambda=0.1$ on FrozenLake, $100$ on controls).
Mean $\pm$ s.e., ten seeds; shading marks task stages.}
\label{fig:curves}
\end{figure}

Figure~\ref{fig:curves} illustrates performance throughout
sequential training of \methodabb and LwF (the strongest baselines with the same assumptions). \methodabb preserves earlier-task performance after task transitions, whereas LwF exhibits temporary performance degradation. This demonstrates that \methodabb's parameter constraints protect retained performance throughout subsequent training very well.

\subsection{Formal Performance Guarantees}
\label{sec:experiments-protocol}

In contrast to the compared baselines, \methodabb provides certified lower bounds on previous-task expected returns even when the true task MDPs are unknown. This is achieved by collecting task data after training (Table~\ref{tab:data-collection}), using it to compute the MDP confidence set and then discarding the collected data. The performance bounds also imply lower bounds on AP and AIP and an upper bound on AF (Equation~\eqref{eq:metric-bounds}). 
% Importantly, certified
bounds are distinct from observed performance and forgetting.

\paragraph{Certification protocols.}
In FrozenLake, \methodabb constructs KL-based transition
confidence sets and reward lower bounds from roughly
1 million transitions collected during training on each task.
We use $\delta_i=0.01$ and $\rho_i=1$, yielding joint confidence $0.95$. These are \emph{end-to-end unknown-MDP} guarantees: the same uncertainty sets are used to construct and certify the retained parameter regions. In the control sequences, we collect additional transitions after task training by environment interactions using the learned policy with adjusted temperature. In those, the joint confidence level is $0.97$. Note that the collected transitions are not used to adapt the policy.

\begin{table}[h]
  \centering
  \footnotesize
  \setlength{\tabcolsep}{4pt}
  \begin{tabular}{@{}lccccc@{}}
    \toprule
                     & $T_1$ & $T_2$ & $T_3$ & $T_4$ & $T_5$ \\
    \midrule
    \multicolumn{6}{@{}l}{\emph{FrozenLake 5$\times$5} (${\approx}$1M training $+$ 64M transitions, $\tau = 1$)} \\
    Wall-clock (min) & 2.7   & 2.4   & 2.5   & 2.4   & 2.5   \\
    Episodes         & 6.3M  & 4.4M  & 3.2M  & 3.7M  & 4.9M  \\
    \addlinespace
    \multicolumn{6}{@{}l}{\emph{Acrobot} (1B transitions, $\tau = 64$)} \\
    Wall-clock (min) & 7     & 7     & 7     & --    & --    \\
    Episodes         & 13.3M & 13.3M & 6.3M  & --    & --    \\
    \addlinespace
    \multicolumn{6}{@{}l}{\emph{MountainCar} (12B transitions, $\tau = 0.1$)} \\
    Wall-clock (min) & 19    & 19    & 19    & --    & --    \\
    Episodes         & 104M  & 173M  & 89M   & --    & --    \\
    \addlinespace
    \multicolumn{6}{@{}l}{\emph{CartPole} (12B transitions, $\tau = 0.1$)} \\
    Wall-clock (min) & 31    & 31    & 31    & --    & --    \\
    Episodes         & 136M  & 138M  & 172M  & --    & --    \\
    \bottomrule
  \end{tabular}
  \caption{Data collection per task for the confidence sets (mean over 10 seeds). Every task's data are rollouts in
    that task by the policy obtained after training on it with temperature \(\tau\).
    FrozenLake: additionally, the ${\approx}$1M transitions collected while training on the task; the 64M
    transitions are collected through the environment interface only, by eight parallel processes (wall-clock and
    episodes refer to this collection), and all of the task's data are deleted once its region is certified.
    Acrobot: one core.
    MountainCar and CartPole: three independent 4B collections run in parallel, one core each.}
  \label{tab:data-collection}
\end{table}

\begin{figure}[h]
    \centering
    \includegraphics[width=1\linewidth]{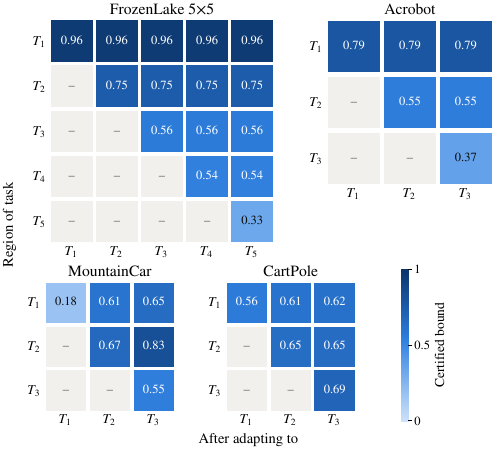}
    \caption{Certified performance bounds for the parameter regions.}
    \label{fig:param-region-bounds}
\end{figure}

\paragraph{Certified bounds and their tightness.}
\begin{figure}[h]
\centering
\includegraphics[width=1\columnwidth]{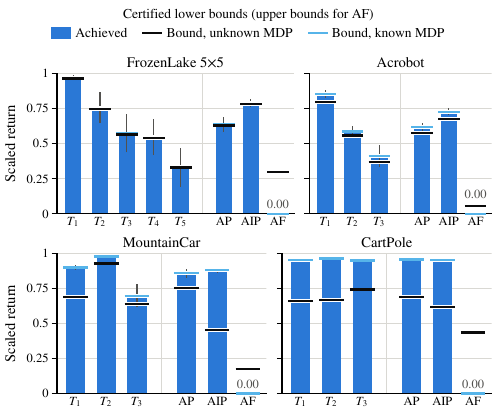}
\caption{\methodabb's achieved normalised performance and certified bounds on individual tasks and aggregate AP, AIP and AF. Bounds are lower bounds except for AF (upper bound).
Unknown-MDP bounds on FrozenLake use data collected after training.
Joint confidence is $0.95$ and $0.97$, respectively;
known-MDP certificates are deterministic. Means over ten seeds.}
\label{fig:bounds}
\end{figure}

Figure~\ref{fig:bounds} compares achieved performance with certified bounds under an unknown MDP. Bounds under the known MDP are included as well to show how model uncertainty affects the tightness of bounds. On Acrobot, the confidence sets give tight bounds: AP $\geq 0.575$, AIP $\geq 0.677$ and AF $\leq 0.058$, against achieved $0.618$, $0.727$ and $0.000$. On FrozenLake they certify AP $\geq 0.618$ and AIP $\geq 0.712$ (achieved $0.729$ and $0.817$). Its AF bound ($\leq 0.362$) is loose because every task's peak return is bounded only by the optimum. On MountainCar the AP bound is similarly tight ($0.752$ versus $0.858$), while AIP and AF are looser ($\geq 0.454$ and $\leq 0.173$). CartPole's bounds are the loosest (AP $\geq 0.690$ versus $0.955$, AF $\leq 0.436$) but still informative. With the known MDP, the certificates of the greedy policies coincide with their achieved returns. These results demonstrate both the ability of \methodabb to certify performance retention and provide useful performance retention bounds.

\subsection{Domain-Incremental Learning}
\begin{figure}[h!]
\centering
\includegraphics[width=.97\columnwidth]{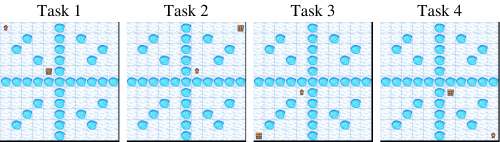}
\includegraphics[width=\columnwidth]{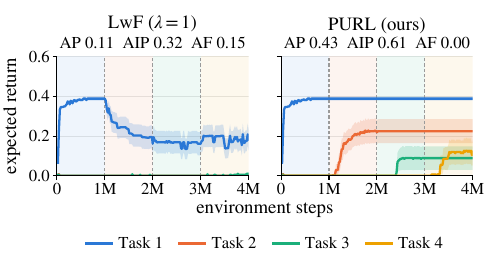}
\caption{Four-rooms domain-incremental tasks (top) and
greedy-policy learning curves of LwF ($\lambda=1$, its best setting) and \methodabb (bottom). Rooms have disjoint
supports and no task-ID input.}
\label{fig:fourrooms}
\end{figure}
To investigate performance retention without task identity,
we consider four disjoint $5\times5$ rooms within an
$11\times11$ FrozenLake (top row in Figure~\ref{fig:fourrooms}). The rooms are separated by walls of holes, and each task has its own start and goal inside one room laid out as the corresponding $5\times5$ task. Slip probability, horizon and discount are as in the task-incremental sequence, and each task is trained for 1 million PPO steps. As opposed to the task-incremental setting,
the policy now does \emph{not} receive a task identifier and states visited in the current room do not overlap with those
of previous tasks.

Figure~\ref{fig:fourrooms} shows that \methodabb achieves
AP/AIP/AF of $0.43/0.61/0.00$, compared with
$0.11/0.32/0.15$ for LwF. Fine-tuning reaches $0.19/0.44/0.66$: it learns each room but forgets almost all earlier ones. CLEAR reaches higher performance
($0.55/0.71/0.01$), but requires storing and replaying
previous-task experiences. \methodabb keeps every room at the return it reached when trained there, and its certified lower bounds hold in all ten seeds, giving AP $\geq 0.32$ with joint confidence $0.96$. Its lower AP than CLEAR reflects limited plasticity: after the first room ($0.86$ of the optimum), later rooms reach only $0.19$--$0.44$ of their optima within the certified regions.

LwF, which was strong in the task-incremental setup, shows a failure mode here. With its best setting ($\lambda=1$), it learns only the first room: its return on rooms 2--4 stays near zero even while they are trained, and it loses more than half of its return on room 1. The reason is that LwF's distillation regulariser is evaluated on current-task states, which lie in the new room and do not cover previously encountered rooms. It therefore holds the policy to its previous outputs where it should adapt, and leaves earlier rooms unprotected. Consistently, when at least a quarter of each task's training episodes start in the other rooms, LwF retains them (AF $\leq 0.07$) and reaches AP up to $0.91$. In contrast, \methodabb restricts policy parameters to certified regions, preserving previous-task performance \emph{independently of which states are visited during subsequent training}: its AF stays at most $0.01$ at every coverage level.

\section{Conclusion}
We introduced \method (\methodabb) -- the first method, to our knowledge, which provides formal performance retention guarantees in continual reinforcement learning. Under unknown task MDPs, our approach guarantees that expected return on previous tasks is lower-bounded with high confidence while adapting to new tasks. In addition to a theoretically sound framework, \methodabb achieves nearly zero forgetting and highly competitive performance in the experiments, thereby reaching a good stability-plasticity trade-off. The tightness of performance guarantees depends on complexity of transition dynamics and is  affected by the size of collected data. Future work could be aimed at increasing tightness of the certified return bounds. Extending our method to continuous and larger-scale tasks with formal guarantees would constitute a significant research progress.

\bibliography{aaai2027}

\clearpage
\appendix

\begin{center}
    \LARGE\bfseries Appendix
\end{center}

\section{Baseline Adaptations}\label{app:baselines}
The shared-policy baselines use the same task sequence and, where applicable, task ID input as PURL. This section records the mechanism used for each baseline and the main difference in retained information.

\paragraph{Learning without Forgetting (LwF)~\citep{Li2018LwF}.} A frozen copy of the preceding policy provides distillation targets on \emph{current-task} states. At task $i$, the objective adds $\lambda\sum_{j<i}\mathbb E_{s\sim\mathcal D_i}\mathrm{KL}(\pi_{\rm old}(\cdot\mid s,j)\|\pi_\theta(\cdot\mid s,j))$ to the current-task RL loss. Distillation temperature is 2; $\lambda=0.1$ on FrozenLake and $100$ on control sequences. No old states are replayed. In disjoint-support tasks, current states need not constrain earlier-task behaviour.

\paragraph{Elastic Weight Consolidation (EWC)~\citep{Kirkpatrick2017EWC}.} Parameter importance is approximated by diagonal Fisher information $F_{i,q}$ at a learned policy $\theta_i$. Later learning adds $\frac\lambda2\sum_q F_{i,q}(\theta_q-\theta_{i,q})^2$. This is a soft local penalty, not a verified constraint on return.

\paragraph{Synaptic Intelligence (SI)~\citep{Zenke2017SI} and Memory Aware Synapses (MAS)~\citep{Aljundi2018MAS}.} Both use a quadratic parameter penalty similar to EWC. SI accumulates parameter contributions to training loss reduction along the optimisation path; MAS estimates importance from output sensitivity. The task-specific importance weights are accumulated without old-task replay. Both depend on proxies for preserving return.

\paragraph{Policy Consolidation (PC)~\citep{Kaplanis2019PolicyConsolidation}.} A cascade of auxiliary policies retains behaviour at increasing timescales using KL-divergence regularisation. Only the current acting policy is deployed. The cascade incurs auxiliary model cost and does not certify old-task expected return.

\paragraph{CLEAR~\citep{Rolnick2019CLEAR}.} The agent mixes current-task updates with old-task replay and behavioural cloning on the replayed transitions. The original off-policy actor-critic update uses V-trace importance-weighted corrections~\citep{Espeholt2018IMPALA}. The supplied experiment uses the default cloning multiplier 1 for control tasks and 3 for FrozenLake. Replay is a different information-access regime from PURL.

\paragraph{GEM and A-GEM~\citep{LopezPaz2017GEM,Chaudhry2019AGEM}.} These methods compute a gradient on a stored set of earlier-task samples, then project the current gradient to avoid first-order increases in earlier empirical loss. GEM constrains each stored task; A-GEM uses a reference gradient averaged across episodic memory. These are sample-based, first-order constraints, not certified lower bounds on true expected returns.

\paragraph{PNN, PackNet and single-task policies~\citep{Rusu2016ProgressiveNN,Mallya2018PackNet}.} PNN adds a new network with lateral connections, freezing previous networks; PackNet freezes task-specific weights and selects binary masks. The reported PNN and single-task networks were parameter-matched to the PURL policy. Earlier acting policies are preserved by architecture, but inference needs the relevant task-specific component and no numerical lower-confidence bound is computed.

\paragraph{Joint training.} Joint training simultaneously optimises across all tasks and therefore has access to their environments. It is provided for a conceptual comparison in Table~\ref{tab:continual_learning_methods}.

\section{Implementation Details}\label{app:implementation}
\paragraph{Parameter-interval IBP.} For each state input, the first layer multiplies the fixed input by interval
weights exactly. After each ReLU the activations are non-negative, so the product of an activation interval and a weight
interval is bounded exactly by splitting the weight by sign; ReLU maps $[\ell,u]$ to $[\max(0,\ell),\max(0,u)]$. The
final layer directly bounds pairwise logit differences, whose effective weight interval for actions $a,b$ is
$[\underline W_a-\overline W_b,\overline W_a-\underline W_b]$; this is tighter than bounding logits separately and
subtracting. Each gap bound is padded outward by $10^{-10}(1+|D|)$ against floating-point error. The formal results
require the final bounds to be sound enclosures; fixed padding alone is not a general substitute for a
machine-checked floating-point error analysis.

\paragraph{Greedy action cover.} A candidate action $a$ is removed only if another action $b$ is proved strictly better throughout the box, i.e., $\underline D_{ba}^\Theta(s)>0$. Therefore all actions that could be greedy are included in $\mathcal A_\Theta(s)$, with ties safely retained. The relaxed policy set permits different allowed actions across states and time, even when no single network in $\Theta$ could make those selections. This deliberate over-approximation makes $L_k(\Theta)$ conservative but uniformly sound.

\paragraph{Interval-simplex LP.} For scores $v(s')=\underline r_i(s,a,s')+\gamma B_{t+1}(s')$, solve $\min_{\underline p\le p\le\overline p,\sum p=1}\sum p(s')v(s')$ by starting at $p=\underline p$ and allocating residual mass $1-\sum\underline p$ in ascending order of $v$, up to $\overline p-\underline p$ per successor. An exchange argument proves optimality: moving mass from a larger-score successor to an available smaller-score successor never increases the objective. The dense sort takes $O(|\mathcal S|\log|\mathcal S|)$ per state-action pair and stage.

For the larger finite control MDPs, the implementation retains observed successors and a window of globally low-valued states when evaluating worst-case mass. Any mass assigned to remaining unenumerated successors is conservatively valued at the next-lowest remaining score. This yields a lower bound on the full LP's minimum when the cutoff is chosen over the current score ordering, hence cannot overstate the certificate. The window sizes were $W=256$ for CartPole, $W=64$ for Acrobot and the full state space for MountainCar. Unvisited states are \emph{not} assigned an optimistic value of zero with negative step rewards: the trivial finite-horizon lower bound is $r_{\min}\sum_{h=0}^{T-t-1}\gamma^h$, and is zero only when the reward lower bound permits it.

\paragraph{GrowBox search.} The search is a heuristic and its soundness rests on the final certificate. It first computes the
singleton policy's $Q$ values on the certification model and defines $T_k(s)$ as the actions within tolerance $\kappa$
of the reference greedy action's value. Bisection selects the largest $\kappa$ for which arbitrary choices within these
sets keep a certified value $\ge J_k^{\min}$. The surrogate then ascends the log-volume of the parameters that influence
non-terminal logits, with augmented-Lagrangian constraints that every excluded action be dominated by some
$b\in T_k(s)$ with margin $m$, and the box is clipped to $\Theta^\cap_{k-1}$ throughout. Every $c$ optimisation steps the box is rounded outward to float32, intersected with $\Theta^\cap_{k-1}$ if necessary and re-certified with
Algorithm~\ref{alg:purl-general-certify}, and the largest passing box is kept. All suites use $3000$ steps with learning rate $0.02$, $c=10$, $m=0.05$, starting half-width $w_0=10^{-5}$ and maximum width $10$. On FrozenLake a search that finds no certified box is retried from $w_0=10^{-8}$ and then $10^{-11}$, and otherwise returns $\{\theta_k\}$. In the control runs certified on confidence sets, the box is grown on the count-based point estimate of the MDP and its float32 enclosure is then certified against the confidence set. If that fails, the box is shrunk towards $\theta_k$ by bisection on its scale
(at most eight certificates), down to $\{\theta_k\}$.

\begin{algorithm}[t]
\caption{\textsc{GrowBox}$(\theta_k,\Theta^\cap_{k-1},\mathbb M_k,J_k^{\min})$}\label{alg:grow}
\begin{algorithmic}[1]
\STATE Construct near-greedy action sets $T_k(s)$; bisect $\kappa$ until their certified value reaches $J_k^{\min}$
\STATE $\Theta\gets[\theta_k-w_0,\theta_k+w_0]\cap\Theta^\cap_{k-1}$; $\Theta^\star\gets\{\theta_k\}$
\FOR{$h=1,\ldots,H_{\rm opt}$}
\STATE Ascend log-volume with augmented-Lagrangian action-exclusion constraints; clip to $\Theta^\cap_{k-1}$
\IF{$h\bmod c=0$}
\STATE $\Theta_{32}\gets$ outward float32 enclosure of $\Theta$, intersected with $\Theta^\cap_{k-1}$
\IF{$\textsc{CertifyParamRegion}(\Theta_{32},\mathbb M_k)\ge J_k^{\min}$}
\STATE $\Theta^\star\gets\Theta_{32}$ if it improves the box-size criterion
\ENDIF
\ENDIF
\ENDFOR
\STATE \textbf{return} $\Theta^\star$
\end{algorithmic}
\end{algorithm}

\paragraph{Projected policy updates.} After every PPO or SAC policy update, each parameter is clamped coordinate-wise to
the current retained orthotope $\Theta^\cap_{k-1}$, which is the Euclidean projection onto the box. The policy starts
task $k$ from $\theta_{k-1}$; critics are not projected. Consequently every policy iterate after the certification of
task $i$ stays in $\Theta^\cap_i\subseteq\Theta_i$. This does not assert any guarantee for the current task before it is
certified.

\section{Experimental Setup}\label{app:experiments}
\paragraph{Protocol.} Seeds 0--9 are used for all reported averages. At task boundaries the expected return of the final
\emph{greedy} policy is computed by exact evaluation on each finite task MDP. The task specification fixes all starting
distributions for evaluation, and the exact optimal finite-MDP return provides $J^{\mathrm{high}}_i$.
$J^{\mathrm{low}}_i$ is $0$ on FrozenLake, $-200$ on MountainCar and Acrobot, and $-400$ on CartPole. The four-rooms
sequence uses four disjoint rooms without a one-hot task ID, unlike the task-incremental sequences. All compared methods
receive the same per-task interaction budget, one million environment steps rounded up to whole rollouts, except
MountainCar PackNet, which was trained for 307{,}200, 204{,}800 and 655{,}360 steps on its three tasks.

\paragraph{PURL hyperparameters and information access.} In FrozenLake, $\zeta_i=1$, $J^{\mathrm{low}}_i=0$,
$\delta_i=0.01$ per task, and one critic carried across tasks. The policy has two 128-unit ReLU hidden layers
(17,540 parameters). PPO trains on a dense potential-shaped reward, whereas evaluation and certificates use the task
reward. Table~\ref{tab:crl-metrics} and Fig.~\ref{fig:curves} use confidence sets built from each task's
${\approx}$1M PPO training transitions. The bounds in Figs.~\ref{fig:param-region-bounds} and~\ref{fig:bounds} come
from a separate run that adds 64M transitions per task, collected through the environment interface by the trained
policy at $\tau=1$ (Table~\ref{tab:data-collection}); in that run each task's data are deleted once its region is
certified, the true MDP is used only for evaluation, and an earlier task keeps the bound certified at its own stage.

In control tasks, $\zeta_i=0.9$ with $J^{\mathrm{low}}_i=-200$ (MountainCar, Acrobot) and $-400$ (CartPole). The runs in
Table~\ref{tab:crl-metrics} certify on the exact finite MDP during adaptation. The bounds in
Figs.~\ref{fig:param-region-bounds} and~\ref{fig:bounds} come from separate runs certified on confidence sets
throughout training (1B transitions per task at $\tau=64$; $\delta_i=0.01$ split $0.008/0.001/0.001$ between
transitions, rewards and the start distribution; the goal set is learned from observed terminations), which reach
AP $0.858$, $0.955$ and $0.618$ on MountainCar, CartPole and Acrobot. Their reported bounds re-certify the regions on
rollouts of the policy saved after each task: 12B transitions at $\tau=0.1$ (three independent 4B collections) for
MountainCar and CartPole and the run's own 1B transitions for Acrobot, with a time-uniform count bound; joint
confidence $\ge0.97$. These runs certify no region after the last task, so the $T_3$ regions in
Fig.~\ref{fig:param-region-bounds} were certified post hoc in the same way (task 3's own data, $\zeta=0.9$, inside
$\Theta^{\cap}_2$). Control rollouts are sampled from the finite MDP's kernel; the learner sees only the samples.

\paragraph{Tuning and comparability.} FrozenLake baselines were tuned on held-out seeds 100--102 at the full budget
by mean AP: EWC $\lambda\in\{500,5000,50000\}$ ($5\times10^4$), SI $c\in\{300,3000,30000\}$ ($3000$, $\xi=0.1$),
MAS $\lambda\in\{1,10,100\}$ ($10$), LwF $\lambda\in\{0.1,1,10\}$ ($0.1$, temperature 2), CLEAR cloning multiplier
$\in\{0.3,1,3\}$ ($3$; 50k-transition buffer, replay fraction 0.5), GEM margin $\in\{0,0.5,1\}$ ($1$) and PC
$\beta\in\{0.1,0.5,2\}$ ($0.5$; 8 policies, $\omega=4$). GEM and A-GEM store 10,240 transitions per task. 

In control tasks, LwF $\lambda=100$ (temperature 2), selected on held-out seeds 100--102 for Acrobot and on the evaluation seeds for MountainCar and CartPole; EWC $\lambda=5000$. SI ($c=368/66.6/594$) and MAS ($\lambda=196/93.2/10.7$ for
MountainCar/CartPole/Acrobot) calibrated to EWC's penalty scale after task 1. CLEAR cloning multiplier 1 with a
1M-transition memory. GEM and A-GEM uses memories of 256 transitions per task. PC has the same settings as in FrozenLake. PackNet retrains for 10\% of each task's steps. PNN and single-task networks are parameter-matched to the PURL policy (hidden widths 28 and 55 in FrozenLake, 22 and 34--35 in the control tasks).

\end{document}